\documentclass[conference,a4paper]{IEEEtran}
\IEEEoverridecommandlockouts

\usepackage{xurl}
\usepackage[hidelinks]{hyperref}
\usepackage[cmex10]{amsmath}
\usepackage{amssymb,amsfonts}
\usepackage{dblfloatfix}
\usepackage{graphicx}
\graphicspath{{figs/}}
\usepackage{booktabs}
\usepackage{siunitx}
\usepackage[numbers,sort&compress]{natbib}
\usepackage{bm}
\usepackage{xcolor}

\usepackage{fontspec}
\begin{document}

\title{\uppercase{Probabilistic daily forecasting of field-scale corn EVI2 trajectories with conditional flow matching}}

\author{\IEEEauthorblockN{Genpei Zhang}
	\IEEEauthorblockA{\textit{Department of Computer Sciences}\\
		\textit{University of Wisconsin--Madison}\\
		Madison, WI, USA\\
		genpei.zhang@wisc.edu}
	\and
	\IEEEauthorblockN{Yudong Chen}
	\IEEEauthorblockA{\textit{Department of Computer Sciences}\\
		\textit{University of Wisconsin--Madison}\\
		Madison, WI, USA\\
		yudongchen@cs.wisc.edu}
	\and
    
	\IEEEauthorblockN{Zhou Zhang}
	\IEEEauthorblockA{\textit{Department of Biological Systems Engineering}\\
		\textit{University of Wisconsin--Madison}\\
		Madison, WI, USA\\
		zzhang347@wisc.edu}
}

\maketitle

\begin{abstract}
Satellite retrievals of crop phenology are largely retrospective, whereas near-real-time (NRT) monitoring needs the not-yet-observed part of the season's vegetation-index trajectory.
The spatiotemporal shape-matching model (SSMM) predicts this part of the two-band enhanced vegetation index (EVI2) trajectory of each \mbox{30-m} pixel from neighboring pixels' curves of the preceding year, and these curves do not respond to the coming weather.
We develop a probabilistic forecaster that generates an ensemble of 32 complete daily EVI2 trajectories for the next 33 days from \mbox{30-m} Harmonized Landsat and Sentinel-2 (HLS) observations and daily weather.
It uses conditional flow matching with a Transformer encoder and a diffusion-Transformer (DiT) decoder, is trained only on real observations and is fine-tuned on the continuous ranked probability score (CRPS) of its ensemble.
To isolate the effect of future weather, the forecast window uses observed weather as a perfect forecast.
Trained on \mbox{2018--2023} and tested on 2024 corn in four U.S.\ Corn Belt states, it had a \mbox{55--67\%} lower CRPS than SSMM in every state and lead range.
In Iowa, its CRPS was also \mbox{10--11\%} and \mbox{10--14\%} below those of quantile LightGBM and a diffusion model, significantly in both lead ranges.
Removing the future weather raised its CRPS by 6\% at \mbox{16--33} days but not at \mbox{1--15} days.
\end{abstract}

\begin{IEEEkeywords}
Crop phenology, EVI2 forecasting, HLS, flow matching, diffusion Transformer, probabilistic forecasting.
\end{IEEEkeywords}

\section{Introduction}

Crop phenology, the timing of developmental stages, sets the calendar for fertilization, irrigation, pest control, and harvest, and determines crop vulnerability to environmental stresses that occur during sensitive stages such as silking and grain filling \citep{lobell2013}.
In the United States, crop phenology is operationally monitored through the weekly Crop Progress Reports of the National Agricultural Statistics Service (NASS), which provide the percentage of planted area that has reached each developmental stage \citep{usdanass_cpr}.
However, these statistics are reported primarily at the state level and therefore cannot resolve the substantial variation in crop development among individual fields \citep{gao2021nrt}.
Crop phenology can also be retrieved from satellite vegetation-index (VI) time series using thresholds, fitted seasonal curves, shape models, or changes in curvature \citep{zhang2003,sakamoto2010,zeng2020}.
The MODIS Land Cover Dynamics product, for example, provides annual land-surface phenology metrics globally at a \mbox{500-m} spatial resolution \citep{ganguly2010}, while Harmonized Landsat and Sentinel-2 (HLS) observations enable retrievals at the \mbox{30-m} field scale \citep{bolton2020}.
However, most conventional satellite retrieval methods require observations spanning the entire growing season, including vegetation conditions before and after each transition.
Consequently, they are primarily retrospective: phenological events can generally be identified only after most or all of the seasonal VI trajectory has been observed, limiting their value for within-season crop monitoring and management \citep{shen2023}.

Near-real-time (NRT) monitoring is needed to provide phenological information early enough to support within-season crop management \citep{gao2021nrt}.
A representative approach is the spatiotemporal shape-matching model (SSMM), which first fuses HLS and geostationary observations to construct a temporally dense two-band enhanced vegetation index (EVI2) time series and then predicts the future trajectory of each \mbox{30-m} pixel using reference curves from neighboring pixels in the preceding year \citep{shen2023,shen2021ssmm}.
SSMM enables phenological events to be detected around or before their occurrence, but its predicted trajectory does not explicitly respond to future weather conditions, even though temperature, drought and excessive rainfall can accelerate, delay or shorten crop development \citep{otkin2018}.
This motivates a weather-responsive deep-learning approach that forecasts the unobserved EVI2 trajectory from recent satellite observations and future weather information.

Recent deep-learning studies have increasingly used Transformer architectures for vegetation forecasting.
DeepGrass applies an autoregressive encoder--decoder Transformer for deterministic forecasting of Sentinel-2 spectral bands and VIs over the next 15 days \citep{farbo2026deepgrass}.
A very recent study combines sparse historical NDVI observations with historical and future weather covariates and predicts three NDVI quantiles at the next three satellite acquisition times \citep{iele2026ndvi}.
However, it describes uncertainty separately at each future observation time and does not generate complete future trajectories.
In this study, we develop a probabilistic forecaster that generates an ensemble of complete daily \mbox{30-m} EVI2 trajectories from HLS observations for the next 33 days, within the range of operational subseasonal weather forecasts \citep{zhou2022gefs}, and thus provides the continuous future VI curves needed for NRT phenology monitoring.
The forecaster uses conditional flow matching and combines a Transformer encoder with a diffusion-Transformer (DiT) decoder \citep{peebles2023}.
It is trained exclusively on real observations and then fine-tuned by minimizing the continuous ranked probability score (CRPS) of its generated ensemble (Section~\ref{sec:method}).
To isolate whether the model can translate future weather into a crop response, we provide observed weather over the forecast period as a perfect weather forecast.
This design removes the influence of weather-forecast errors, while integration with operational weather forecasts is left for future work.
We evaluate the model on 2024 corn data from four Corn Belt states and compare it with SSMM and four baselines using the same inputs.

\begin{figure}[t]
	\centering
	\includegraphics[width=\columnwidth]{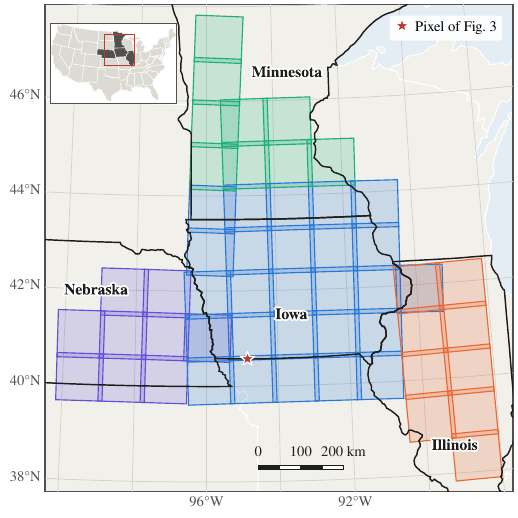}
	\caption{Study area: the 53 HLS tiles, colored by state (26 in Iowa and 9 each in Illinois, Minnesota and Nebraska). Star: the corn pixel of Fig.~\ref{fig:rolling}.}\label{fig:map}
\end{figure}

\section{Data}

The study focused on four major corn-producing states in the U.S.\ Corn Belt: Iowa, Illinois, Minnesota and Nebraska (Fig.~\ref{fig:map}).
The study area comprised 53 HLS tiles, including 26 tiles in Iowa and 9 tiles in each of the other three states.
The annual USDA National Agricultural Statistics Service Cropland Data Layer (CDL) was used to extract corn pixels \citep{boryan2011}.
All samples were defined at the \mbox{30-m} HLS pixel scale.
Within each county, spatial blocks of corn pixels were sampled for model training, and each pixel contributed one sample at every forecast issue date $t$.
Issue dates were spaced \mbox{3--4} days apart between days of year 50 and 337.
For the 2024 test set, up to 600 corn pixels were sampled from each tile, yielding 11{,}865 pixels in Iowa (99 counties), 5{,}400 in Illinois (75 counties), 5{,}160 in Minnesota (56 counties) and 5{,}400 in Nebraska (56 counties).

EVI2 \citep{jiang2008} was calculated from cloud- and shadow-masked HLS v2.0 surface reflectance observations \citep{claverie2018}.
For each of the 90 days preceding $t$, the input time series contained the mean EVI2 of all valid observations on that day, an observation-availability flag and the temporal distance from the issue date.
Days without a valid observation were filled by linear interpolation.
Meteorological inputs were obtained from gridMET \citep{abatzoglou2013} and included daily maximum and minimum air temperature, precipitation, vapor pressure deficit and shortwave radiation for the 90-day historical period and the 33-day forecast period.
The model received the day of year and the latitude and longitude of each pixel as contextual variables.

The prediction target was daily EVI2 from $t+1$ to $t+33$.
The training loss and evaluation metrics were calculated only on days with valid HLS observations, which accounted for 15\% of all target days.
A separate model was trained for each state using data from \mbox{2018--2023}, with 10\% of the counties reserved for validation, and evaluated on 2024 data.

\begin{figure*}[t]
	\centering
	\includegraphics[width=\textwidth]{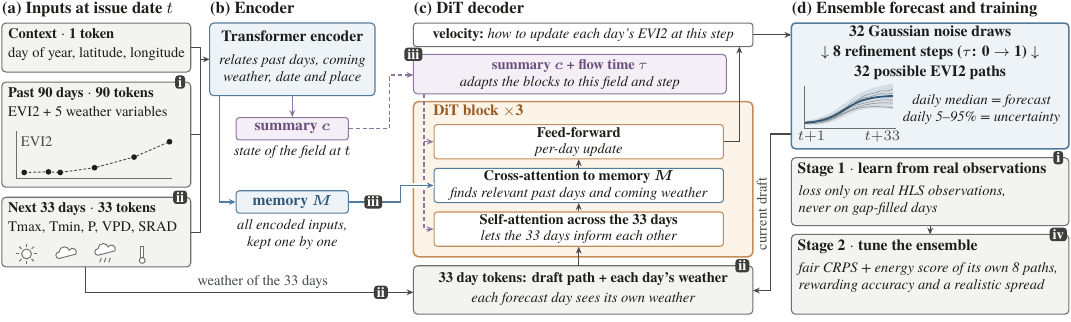}
	\caption{Model overview. (a) Inputs at issue date $t$. (b) Encoder. (c) DiT decoder, applied at each of the 8 sampling steps. (d) Ensemble sampling and the two training stages. Network sizes and equations are given in Section~\ref{sec:method}, and i--iv mark the four design choices listed there.}\label{fig:arch}
\end{figure*}

\section{Method}\label{sec:method}

\textbf{Conditional flow matching.}
At issue date $t$, the forecaster (Fig.~\ref{fig:arch}) samples the future trajectory $\bm{x}_1=(x_{t+1},\dots,x_{t+33})$ from $p(\bm{x}_1\mid\bm{h},\bm{w},\bm{s})$, given the past series $\bm{h}$ (90 days of EVI2, flags and weather), the weather $\bm{w}$ of the 33 coming days and the context $\bm{s}$ (day of year, latitude, longitude).
Flow matching \citep{lipman2023,liu2023rf} learns a velocity field $v_\theta$ that moves Gaussian noise $\bm{x}_0\sim\mathcal{N}(\bm{0},\bm{I})$ along the straight path $\bm{x}_\tau=(1-\tau)\bm{x}_0+\tau\bm{x}_1$, $\tau\in[0,1]$, to the data, by minimizing
\begin{equation}
\mathcal{L}(\theta)=\mathbb{E}\,\big\|\bm{m}\odot\big(v_\theta(\bm{x}_\tau,\tau\mid\bm{h},\bm{w},\bm{s})-(\bm{x}_1-\bm{x}_0)\big)\big\|^2 ,
\end{equation}
where $\bm{m}$ marks the days with a real HLS observation.
Missing target days are filled by interpolation so that $\bm{x}_\tau$ is complete, but they do not enter the loss.
The flow time $\tau$ is drawn from a logit-normal distribution \citep{esser2024}, which concentrates training on intermediate times.
At inference, 8 Euler steps of $d\bm{x}/d\tau=v_\theta$ from 32 noise draws give 32 trajectories. Their daily median is the point forecast, and their spread expresses the uncertainty.

\textbf{Transformer encoder.}
The encoder (3 layers, width 192, 4 heads, dropout 0.2) reads 124 tokens: one context token, 90 past-day tokens and 33 forecast-weather tokens, each a linear embedding of its inputs plus a learned position embedding (Fig.~\ref{fig:arch}b).
Its 124 output tokens form the memory $\bm{M}$, and the context token's output is projected to the context vector $\bm{c}$.

\textbf{DiT decoder.}
The velocity field is a conditional Transformer over the 33 forecast days, built from three DiT blocks \citep{peebles2023} of width 192 with 4 heads (Fig.~\ref{fig:arch}c).
Day $d$ enters as a token embedding its noisy value $x_{\tau,d}$, its weather and its index.
A conditioning vector $\bm{e}=\mathrm{MLP}(\phi(\tau))+\bm{W}\bm{c}$, with $\phi$ sinusoidal features of the flow time, gives the self-attention over the 33 days and the feed-forward layer of every block (each denoted $F$) their own scale $\bm{\gamma}$, shift $\bm{\beta}$ and gate $\bm{\alpha}$:
\begin{equation}
\bm{z}\leftarrow\bm{z}+\bm{\alpha}\odot F\big(\mathrm{LN}(\bm{z})\odot(1+\bm{\gamma})+\bm{\beta}\big).
\end{equation}
The layers producing $\bm{\gamma},\bm{\beta},\bm{\alpha}$ and the output layer are initialized to zero (adaLN-Zero), so both branches start closed and the velocity field starts at zero.
Between the two, a cross-attention layer lets each forecast day query the memory $\bm{M}$, i.e., the individual past days and forecast-weather days rather than only their summary $\bm{c}$.
A final adaptive layer normalization and a linear layer return each day's velocity.

\textbf{Design choices.}
(i) Daily EVI2 trajectories are generated at the \mbox{30-m} HLS pixel scale directly from irregular HLS observations, with the loss calculated only on days with valid observations.
(ii) The coming weather enters both the encoder and each day's decoder token, so that the ensemble can respond to it.
(iii) Every flow step is conditioned on a summary of the pixel (adaptive layer normalization) and on all encoded inputs (cross-attention).
(iv) The sampler is fine-tuned on the CRPS of its own ensemble.

\textbf{Training.}
The first stage minimizes $\mathcal{L}$ with AdamW (learning rate $5\times10^{-4}$, weight decay $10^{-4}$, batch 2048, cosine schedule with one warm-up epoch) for at most 60 epochs, with early stopping on the validation loss (patience 12).
The second stage fine-tunes for 4 short epochs (5\% subsamples, learning rate $10^{-4}$) on the fair CRPS \citep{ferro2014} and the energy score \citep{gneiting2007} of 8 trajectories sampled with the same 8 Euler steps, plus $0.1\,\mathcal{L}$, and keeps the epoch with the lowest validation CRPS.

\section{Experimental setup}\label{sec:setup}

Forecasts were issued weekly from April 29 to September 2, 2024 (day of year \mbox{120--246}, 19 issue dates) for every test pixel.
On every forecast day with a real HLS observation, we report the mean absolute error (MAE) of the median trajectory, the CRPS of the 32-member ensemble \citep{gneiting2007} and the coverage of the \mbox{5--95\%} interval.
Scores are grouped into leads of \mbox{1--15} days, the range of the standard 16-day GEFS forecasts, and \mbox{16--33} days, that of their 35-day extension \citep{zhou2022gefs}.
Statistical differences between methods were assessed using 1{,}000 paired county-cluster bootstrap resamples.
A difference was considered significant when its 95\% bootstrap confidence interval excluded zero.

All baselines use the same samples and years. The learned ones also share our inputs and, like ours, are trained on real observations only.
\emph{LightGBM} \citep{ke2017} fits one model of 400 trees per lead day and quantile (0.05, 0.25, 0.5, 0.75, 0.95), and 32 trajectories are read off the quantile function.
\emph{GRU} \citep{cho2014} and \emph{Transformer} \citep{vaswani2017} (non-autoregressive, 3+3 layers, width 192) are encoder--decoders trained with the mean squared error, and each gives one trajectory.
\emph{Diffusion} is a denoising diffusion probabilistic model \citep{ho2020} whose one-dimensional U-Net (about 4.0\,M parameters, as many as ours) denoises the 33 forecast days of a 128-day sequence carrying the past observations, weather and context in other channels. It samples 32 trajectories with all 1000 ancestral steps.
\emph{SSMM} needs no training and uses no weather. We re-implemented it following \citet{shen2021ssmm,shen2023} with the shape-matching rules of the authors' public code \citep{zhang2020hlsviirs}, drawing reference candidates only from pixels within 3\,km that lay in corn fields in any of five surrounding years. It received the same HLS observations as all other methods (no geostationary ABI data), and its 3-day composites were interpolated linearly to days.

\begin{table}[t]
\centering
\caption{Iowa corn, 2024: MAE of the median and CRPS ($\times 100$) by lead (days) on days with an HLS observation (99 counties). Bold / underlined: lowest / second lowest per column. $^{\dagger}$: 95\% county-bootstrap interval of the difference entirely in our favor. None favored a baseline. Single-trajectory forecasts have CRPS $=$ MAE.}\label{tab:iowa}
\setlength{\tabcolsep}{5pt}
\normalsize
\begin{tabular}{l rr rr}
\toprule
 & \multicolumn{2}{c}{MAE} & \multicolumn{2}{c}{CRPS} \\ \cmidrule(lr){2-3} \cmidrule(lr){4-5}
Method & 1--15 & 16--33 & 1--15 & 16--33 \\
\midrule
SSMM & 8.22$^{\dagger}$ & 11.98$^{\dagger}$ & 8.22$^{\dagger}$ & 11.98$^{\dagger}$ \\
LightGBM & 4.13$^{\dagger}$ & 6.79$^{\dagger}$ & 3.07$^{\dagger}$ & \underline{4.97}$^{\dagger}$ \\
GRU & 3.89$^{\dagger}$ & \underline{6.16}$^{\dagger}$ & 3.89$^{\dagger}$ & 6.16$^{\dagger}$ \\
Transformer & \textbf{3.70} & 6.30$^{\dagger}$ & 3.70$^{\dagger}$ & 6.30$^{\dagger}$ \\
Diffusion & 4.09$^{\dagger}$ & 6.87$^{\dagger}$ & \underline{3.06}$^{\dagger}$ & 5.17$^{\dagger}$ \\
\midrule
Ours & \underline{3.71} & \textbf{6.00} & \textbf{2.75} & \textbf{4.44} \\
\bottomrule
\end{tabular}
\end{table}

\begin{figure*}[!t]
	\centering
	\includegraphics[width=\textwidth]{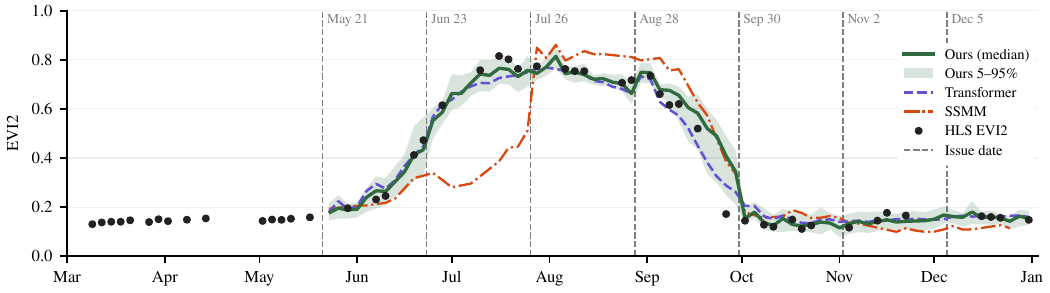}
	\caption{A corn pixel in Iowa through 2025, models of Table~\ref{tab:iowa}. A forecast was issued every 33 days from May 21 (dashed lines) from the HLS observations up to that date, and the forecasts are joined into one curve. Dash-dotted: SSMM \citep{shen2023}. Dots: HLS EVI2 (3-day composites).}\label{fig:rolling}
\end{figure*}

\begin{figure}[t]
	\centering
	\includegraphics[width=\columnwidth]{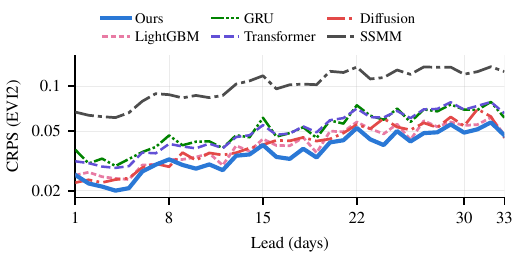}
	\caption{Iowa corn, 2024: CRPS by lead day (log scale), all issue dates and pixels pooled.}\label{fig:lead}
\end{figure}

\begin{table}[t]
\centering
\caption{Corn, 2024, ours in the four states: CRPS ($\times 100$) by lead (days), mean 5--95\% coverage (nominal 0.90), and CRPS change relative to SSMM (mean of the two lead ranges, significant in each).}\label{tab:groups}
\setlength{\tabcolsep}{5pt}
\normalsize
\begin{tabular}{l rr c r}
\toprule
State & 1--15 & 16--33 & Cov. & vs.\ SSMM \\
\midrule
Iowa & 2.75 & 4.44 & 0.71 & $-$64.8\% \\
Illinois & 3.24 & 4.77 & 0.75 & $-$56.8\% \\
Minnesota & 2.97 & 5.24 & 0.73 & $-$64.3\% \\
Nebraska & 2.74 & 4.45 & 0.72 & $-$64.3\% \\
\bottomrule
\end{tabular}
\end{table}

\section{Results}\label{sec:results}

\textbf{Comparison with baselines (Iowa corn).}
Our method had the lowest CRPS in both lead ranges (Table~\ref{tab:iowa}), and 19 of the 20 differences were significantly in its favor.
Our CRPS was \mbox{10--14\%}, \mbox{10--11\%} and \mbox{63--67\%} lower than those of the diffusion model, LightGBM and SSMM, and our MAE \mbox{9--13\%}, \mbox{10--12\%} and \mbox{50--55\%} lower.
SSMM performed worst because it was designed to fuse GOES and HLS data before shape matching, making it less robust when applied to HLS-only inputs (Fig.~\ref{fig:rolling}).
The GRU and the Transformer came close in MAE (the Transformer's was 0.2\% lower at \mbox{1--15} days, not significantly), but each gives a single trajectory, whose CRPS equals its MAE, so our ensemble lowered the CRPS by \mbox{26--30\%}. At leads of \mbox{26--32} days in Fig.~\ref{fig:rolling}, its \mbox{5--95\%} interval was \mbox{0.22--0.24} wide where EVI2 changed fast (June, September) but \mbox{0.06--0.09} where it was stable (August, December).
By lead day, our CRPS was the lowest on 30 of the 33 days (Fig.~\ref{fig:lead}).
All three ensembles were under-dispersed, with \mbox{5--95\%} intervals covering \mbox{0.67--0.75} of the observations against the nominal 0.90 (ours \mbox{0.68--0.74}).
Without the second training stage, our intervals covered only \mbox{0.48--0.49} and our CRPS was \mbox{7--9\%} higher, significantly in both lead ranges.

\textbf{Role of future weather (Iowa corn).}
Removing future-weather inputs and retraining increased CRPS by 6\% at \mbox{16--33} days, but had no significant effect at \mbox{1--15} days.
Replacing the observed forecast-period weather with the \mbox{2018--2023} mean daily weather increased CRPS by 6\% beyond day 15.
These results indicate that future weather information primarily improves EVI2 forecasts beyond two weeks.
Even with the mean daily weather (climatology), the CRPS stayed \mbox{61--67\%} below that of SSMM, significantly in both lead ranges.

\textbf{Four states.}
In all four states (Table~\ref{tab:groups}), the CRPS was \mbox{55--67\%} lower than that of SSMM, significantly in both lead ranges.
The MAE was \mbox{0.037--0.044} at \mbox{1--15} days and \mbox{0.060--0.070} at \mbox{16--33} days, and the coverage ranged from 0.71 in Iowa to 0.75 in Illinois.
Owing to computational cost, the other three states were compared with SSMM only.

\textbf{Example.}
Fig.~\ref{fig:rolling} follows one corn pixel through 2025, a year used for neither training nor testing.
The joined forecasts followed the green-up, the July peak and the September decline.
On the 36 observed 3-day composites after May 21, the MAE was 0.027 for ours, 0.029 for the Transformer and 0.112 for SSMM (35 composites), and 30 composites fell inside our \mbox{5--95\%} interval.
The SSMM forecast issued on June 23 rose about a month late, because the matched reference curve was delayed by 21 days, the largest shift allowed.

\section{Conclusion}

We presented a conditional flow-matching forecaster that turns irregular \mbox{30-m} HLS observations and daily weather into ensembles of daily EVI2 trajectories for the next 33 days.
With observed weather as a perfect forecast, its CRPS was \mbox{55--67\%} lower than that of SSMM across four Corn Belt states and significantly outperformed all four other baselines in Iowa.
Future weather improved forecasts mainly beyond two weeks, but the \mbox{5--95\%} intervals remained under-dispersed, with coverage of \mbox{0.71--0.75}.
Future work will use GEFSv12 ensembles \citep{zhou2022gefs} and account for weather and HLS uncertainty to calibrate trajectories before detecting growth stages.


\pagebreak
\small
\bibliographystyle{IEEEtranN}
\bibliography{refs}

\end{document}